# Level-set-guided CNN-based Segmentation of CTPA Scans for Pulmonary Emboli Extraction

Dimitra-Christina C. Koutsiou
Dept. of Computer Science and Biomedical Informatics
University of Thessaly
Lamia, Greece
dkoutsiou@uth.gr

Michalis A. Savelonas
Dept. of Computer Science and Biomedical Informatics
University of Thessaly
Lamia, Greece
msavelonas@uth.gr

Foteini Malli
Dept. of Nursing
University of Thessaly
Larissa, Greece
fmalli@uth.gr

Dimitris K. Iakovidis
Dept. of Computer Science and Biomedical Informatics
University of Thessaly
Lamia, Greece
diakovidis@uth.gr

***Abstract*—Pulmonary embolism (PE) is a severe cardiovascular condition that requires prompt and accurate diagnosis to prevent life-threatening complications. Computed tomography pulmonary angiography (CTPA) is the primary imaging modality for PE diagnosis. However, the manual analysis of CTPA scans remains challenging due to high anatomical variability, low contrast, and limited annotated data. Recent advances in deep learning (DL) have shown promise in automating CTPA image segmentation for PE boundary extraction. However, challenges remain, associated with the small size of PE and the associated class imbalance within CTPA scans, as well as with the generalization capability that is affected by limited available annotations. In this work, we introduce a DL-based segmentation method that integrates a novel loss function variant, the adaptive level-set (ALS) loss, which encompasses spatial and boundary information. The ALS loss aids the model to cope with the small size of PE and the associated class imbalance within CTPA images, whereas it acts as an inherent noise filtering mechanism and strengthens generalization capability. The experimental evaluation, conducted on public PE datasets, demonstrates that the proposed method achieves enhanced segmentation performance and generalization capability, when compared to state-of-the-art methods.**

***Keywords—Pulmonary embolism, deep learning, level-sets, medical image segmentation***

## I. Introduction

Pulmonary embolism (PE) is a critical and potentially fatal cardiopulmonary condition, resulting primarily from thrombus migration into pulmonary arteries. This leads to obstruction of perfusion, impaired gas exchange, and, in severe cases, cardiopulmonary decompensation [1]. Timely and accurate diagnosis is crucial to reduce mortality. Computed tomography pulmonary angiography (CTPA) currently serves as the gold standard imaging modality. In this context, semantic segmentation of CTPA scans has gained increasing research attention, as it enables precise localization of embolic regions and supports radiologists by reducing interpretation time and aiding diagnostic consistency [2].

Despite advances in medical imaging and computational tools, several challenges persist in CTPA image segmentation for PE boundary extraction. These include: i) significant class imbalance due to the sparsity of embolic regions relative to normal tissue, ii) limitations in the availability of high-quality, labeled datasets, since manual annotation of emboli remains a labor-intensive, expert-driven process.

Recent research has increasingly focused on deep learning (DL) models, particularly convolutional neural networks (CNNs) and vision transformer-based architectures. AANet [3] is a 3D CNN that incorporates artery information by means of artery context fusion blocks, in order to jointly detect arteries and PEs. AANet combines multi-scale features and leverages vessel context as soft attention, in order to extract PE boundaries inside the arteries using the Even Dice (ED) loss function. SCUNet++[4] combines SWIN Transformer encoders with dense skip connections to preserve both local and global context, and maintain accurate boundary extraction on public CTPA datasets. P-Mask R-CNN [5] is a Mask R-CNN variant, aiming to enhance PE detection. It upsamples feature maps, in order to capture small emboli, and restricts anchor extraction to high-probability candidate regions, reducing computational cost and eliminating irrelevant anchors. The weakly supervised learning method proposed in [6] aims to cope with sparse pixel-level annotations, by employing model explainability to generate fine-grained masks from coarse image-level labels. A two-stage approach is proposed in [7] for efficient segmentation and quantification of PEs in CTPA images. The first stage uses an attention-based lightweight deep network for accurate CTPA image segmentation, while the second stage performs quantitative analysis to assess clot extent. Other DL-based frameworks include methods such as TSNet [8] and hybrid transformer-based methods, like VB-Net [9] and PE-MVCNet [10], further underscoring the potential of learning anatomical and contextual priors for CTPA image segmentation, even under weakly or semi-supervised settings.

Despite intensive research, significant limitations persist, such as the indistinct boundaries of thrombi in CTPA images as well as the limited size and the low quality of annotated datasets,

This work is part of the European project SEARCH, which is supported by the Innovative Health Initiative Joint Undertaking (IHI JU) under grant agreement No. 101172997. The JU receives support from the European Union’s Horizon Europe research and innovation programme and COCIR, EFPIA, Europa Bio, MedTech Europe, Vaccines Europe, Medical Values GmbH, Corsano Health BV, Syntheticus AG, Maggioli SpA, Motilent Ltd, Ubitech Ltd, Hemex Benelux, Hellenic Healthcare Group, German Oncology Center, Byte Solutions Unlimited, AdaptIT GmbH. Views and opinions expressed are however those of the author(s) only and do not necessarily reflect those of the aforementioned parties. Neither of the aforementioned parties can be held responsible for them.

impeding the generalization of models in real-world clinical settings. The level-set (LS) formulation of active contours [11] employs an implicit representation of curves, allowing for flexible changes in topology such as contour merging or splitting. LS-based active contours have been successfully applied in medical image segmentation, providing robustness against noise and facilitating stable convergence [12],[13].

This work addresses clinical decision support (CDS) through CTPA image segmentation for PE boundary extraction, by means of a CNN model integrating a novel LS loss variant, named adaptive LS (ALS) loss. The latter encompasses spatial and boundary information, aiding the model to cope with the small size of PE and the associated class imbalance within CTPA scans, whereas it acts as an inherent noise filtering mechanism and strengthens generalization capability.

The rest of this paper is organized as follows: Section II describes the proposed method, Section III presents the experimental evaluation and Section IV summarizes the main conclusions of this work.

## II. ADAPTIVE LS-BASED CNN

We introduce the adaptive LS (ALS) loss to effectively capture PE boundary information and integrate this ALS loss with a hybrid CNN architecture. The backbone network (AANet and SCUNet++) is responsible for extracting semantic features from 3D CTPA scans. Rather than relying solely on standard pixel-wise loss functions, we employ the ALS loss directly into the training objective. The strength of this strategy is two-fold: i) small-scale texture is learned by CNNs and ii) anatomical structure and boundary coherence are preserved by LS-based regularization. The ALS loss guides the delineation of embolic regions, especially in ambiguous or low-contrast areas, and enhances generalization to unseen data.

The ALS loss variant integrated can be defined as follows:

$$
\begin{aligned}
&\mathcal{L}_{ALS} = \mu \cdot Length(C) + (1 - TP_{norm}) \cdot \mathcal{E}_{inside(C)} \\
&\qquad + FN_{norm} \cdot \mathcal{E}_{outside(C)} \overset{\mu=0}{\Longrightarrow} \\
&\mathcal{L}_{ALS} = (1 - TP_{norm}) \cdot \lambda_1 \int_{inside(C)} |\mathcal{U}_{GT} - \tilde{c}^{+}|^2 dxdy \\
&\qquad + FN_{norm} \cdot \lambda_2 \int_{outside(C)} |\mathcal{U}_{GT} - \tilde{c}^{-}|^2 dxdy \Rightarrow \\
&\mathcal{L}_{ALS} = (1 - TP_{norm}) \cdot \lambda_1 \int_{\Omega} |\mathcal{U}_{GT} - \tilde{c}^{+}|^2 \theta\big(\tilde{\varphi}(x,y)\big) dxdy \\
&\qquad + FN_{norm} \cdot \lambda_2 \int_{\Omega} |\mathcal{U}_{GT} - \tilde{c}^{-}|^2 \Big(1 - \theta\big(\tilde{\varphi}(x,y)\big)\Big) dxdy
\end{aligned}
\tag{1}
$$

where $\mathcal{U}_{GT}$ refers to the binary ground truth image, $\theta$ is the heaviside function, $TP_{norm}$, $FN_{norm}$ are normalized true positive and false negative metrics used to weight the regional losses, $\mu \geq 0, \lambda_1, \lambda_2 > 0$ are weighting parameters, $C$ is the boundary defined by the binary segmentation and $\tilde{\varphi}$ is the level-set function. The terms $\mathcal{E}_{inside(C)}$ and $\mathcal{E}_{outsideC)}$ correspond to region-based fitting energies that measure the discrepancy between the ground truth $\mathcal{U}_{GT}$ and the piecewise constant approximations $\tilde{c}^{+}$ and $\tilde{c}^{-}$, inside and outside the contour $C$, respectively. In classical level-set models, the length term is scale-sensitive. The waiting parameter $\mu$ is set to 0, considering the large variability in PE size. A length regularizer would have biased segmentation against clinically relevant structures, including very small emboli. The terms $\tilde{c}^{+}$ and $\tilde{c}^{-}$ are the weighted average of the region $\mathcal{U}_{GT}$, as determined by the level-set function $\tilde{\varphi}$:

$$
c^{+}(\varphi) = \frac{\int_{\Omega} u_{GT}(x,y)\theta\big(\varphi(x,y)\big)dx\,dy}{\int_{\Omega} \theta\big(\varphi(x,y)\big)dx\,dy} \tag{2}
$$

$$
c^{-}(\varphi) = \frac{\int_{\Omega} u_{GT}(x,y)(1 - \theta\big(\varphi(x,y)\big))dx\,dy}{\int_{\Omega} \Big(1 - \theta\big(\varphi(x,y)\big)\Big)dx\,dy} \tag{3}
$$

where $\Omega$ is denoted as the image region.

The ALS loss is integrated with AANet [3], so as to leverage spatial regularization by means of LS-based probability maps. AANet is a U-Net-based architecture with an artery context fusion (ACF) block, which integrates multi-scale features and vessel context via dilated convolutions and soft artery priors, in order to distinguish emboli from veins and soft tissue. Additionally, the ED loss [3] is a hybrid loss function that is used to combine batch-wise and foreground-sensitive Dice losses, in order to improve gradient stability and focus on small PE regions.

## III. RESULTS

### *A. Datasets and Evaluation Metrics*

We have conducted image segmentation experiments on CAD-PE [14], a publicly available dataset that comprises 91 CTPA scans, all confirmed as PE positive. Each scan has been meticulously annotated by at least one experienced radiologist, with all embolic clots manually delineated. The experiments were conducted with a batch size of 16 and a learning rate of 0.0001, using AdamW as the optimizer.

As evaluation metric, we have used the Free-Response Receiver Operating Characteristic (FROC), which is a variant of traditional Receiver Operating Characteristic (ROC), plotting lesion-level sensitivity (true positive fraction - TPF) against the average number of false positives per image (FPs/image). FROC is widely used in medical imaging challenges in order to evaluate lesion-level detection and segmentation quality. Each connected component in the ground-truth mask is treated as an individual PE, and the clinical objective is correct localization with minimal false positives. It should be noted that Dice coefficient or intersection over union (IoU) emphasize boundary overlap and are overly sensitive to small spatial deviations, which is suboptimal in PE applications. We report sensitivity at standard FP rates: 0.5, 1, 2, 3, 4, 5, and 6 FP/scan. These represent typical working points in clinical scenarios [3]:

- 0.5 FP/scan mimics strict screening setups (minimize alarm burden).
- 2–3 FP/scan balances sensitivity and workload.
- >4 FP/scan indicates aggressive segmentation that may sacrifice specificity.

## *B. Experimental Results*

Tables I-III present the experimental results for the CAD-PE dataset. The experimental results have been obtained by training AANet using either the proposed ALS loss (AANet+ALS), or the ED loss (AANet+ED), whereas 71 CTPA scans are used for training and 20 CTPA scans for testing, as described in [3]. We have also conducted experiments using the 80% and the 60% of the training set, in order to evaluate the generalization capability of each training strategy.

Table I shows the results when 100% of the training set is used. AANet+ALS demonstrates superior sensitivity against AANet+ED at low FP rates (0.5–3.0 FP/scan). This indicates that training with the ALS loss yields better performance with fewer FP PE detections, whereas the AANet+ED achieves improved sensitivity under more permissive FP rates. Specifically, at 0.5 FP/scan, AANet+ALS reaches 73.1%, while AANet+ED reaches only 60.2%. Furthermore, the mean FROC score, representing average sensitivity over a range of FP rates, is higher for the AANet+ALS (81.1%) compared to AANet+ED (78.3%).

Table II presents the comparative results of AANet+ALS and AANet+ED obtained when 80% of the training set is used. The results are consistent with the experiments conducted on the entire dataset (Table I), with AANet+ALS outperforming AANet+ED at low FP rates (0.5–3.0 FP/scan). Notably, at 0.5 FP/scan, AANet+ALS reaches a sensitivity of 72.2%, as opposed to 45.4% with AANet+ED, demonstrating significantly improved PE detection with fewer false alarms. This trend persists up to 3.0 FP/scan, where AANet+ALS still outperforms AANet+ED. Beyond 4.0 FP/scan, both methods converge to similar sensitivity values (~84.3%), suggesting comparable performance when higher FP tolerance is permitted. The mean FROC score is substantially higher for AANet+ALS (80.8%), when compared to AANet+ED (73.7%). Moreover, it can be observed that AANet+ALS achieves improved performance despite, being trained on only 80% of the available data. This suggests that the ALS loss aids generalization, enabling the model to learn more discriminative and morphology-aware features from fewer annotated examples.

Table III shows the FROC of AANet+ALS and AANet+ED, when 60% of the training set is used. Even under further reduction of the training data, AANet+ALS consistently maintains superior sensitivity, especially at lower false positive rates (0.5–3.0 FP/scan). At the critical low threshold of 0.5 FP/scan, AANet+ALS, achieves 67.6% sensitivity, outperforming AANet+ED, which obtains 51.9%. The performance margin remains consistent across intermediate FP levels, with AANet+ALS retaining its advantage up to 3.0 FP/scan. From 4.0 FP/scan onward, performance between the two methods begins to converge. However, AANet+ALS still holds a slight edge, reaching 85.2% sensitivity at both 5.0 and 6.0 FP/scan, compared to 82.4% of AANet+ED. The mean FROC score achieved by AANet+ALS is 79.6%, still higher than the 74.9% of AANet+ED.

These results reinforce earlier observations that the ALS loss enhances the generalization capability of the CNN model, allowing for more effective feature learning even with substantially reduced training data. The fact that AANet+ALS retains high sensitivity and low FP with only 60% of the training set demonstrates its robustness to data scarcity, making it especially suitable for clinical applications such as CTPA image segmentation, where annotated datasets are often limited or imbalanced. Fig 1-3 shows the FROC curve for training on the 100%, 80% and 60% of the training set, respectively. In all cases, the FROC curve obtained for the AANet+ALS method encloses a larger area than the corresponding curve of AANet+ED. In particular, AANet+ALS achieves higher sensitivity at lower FP rates per image. This indicates that the proposed segmentation strategy is more effective in detecting TPs, while minimizing FPs.

AANet+ALS and AANet+ED loss values are depicted in Fig. 4-6 and the segmentation examples of both methods are presented in Fig. 7. No evidence of overfitting can be observed. It should be noted that the numerical values of different loss functions cannot be compared.

TABLE I. FROC COMPARATIVE RESULS USING 100% OF THE TRAINING SET

| **FP/Scan** | **Sensitivity** | |
| --- | --- | --- |
| | ***AANet+ALS*** | ***AANet+ED*** |
| 0.5 | 73.1% | 60.2% |
| 1.0 | 76.9% | 74.1% |
| 2.0 | 80.6% | 78.7% |
| 3.0 | 84.3% | 81.5% |
| 4.0 | 84.3% | 83.3% |
| 5.0 | 84.3% | 84.3% |
| 6.0 | 84.3% | 84.3% |
| ***FROC score*** | 81.1% | 78.3% |

TABLE II. FROC COMPARATIVE RESULS USING 80% OF THE TRAINING SET

| **FP/Scan** | **Sensitivity** | |
| --- | --- | --- |
| | ***AANet+ALS*** | ***AANet+ED*** |
| 0.5 | 72.2% | 45.4% |
| 1.0 | 75.9% | 61.1% |
| 2.0 | 81.5% | 77.8% |
| 3.0 | 83.3% | 79.6% |
| 4.0 | 84.3% | 83.3% |
| 5.0 | 84.3% | 84.3% |
| 6.0 | 84.3% | 84.3% |
| ***FROC score*** | 80.8% | 73.7% |

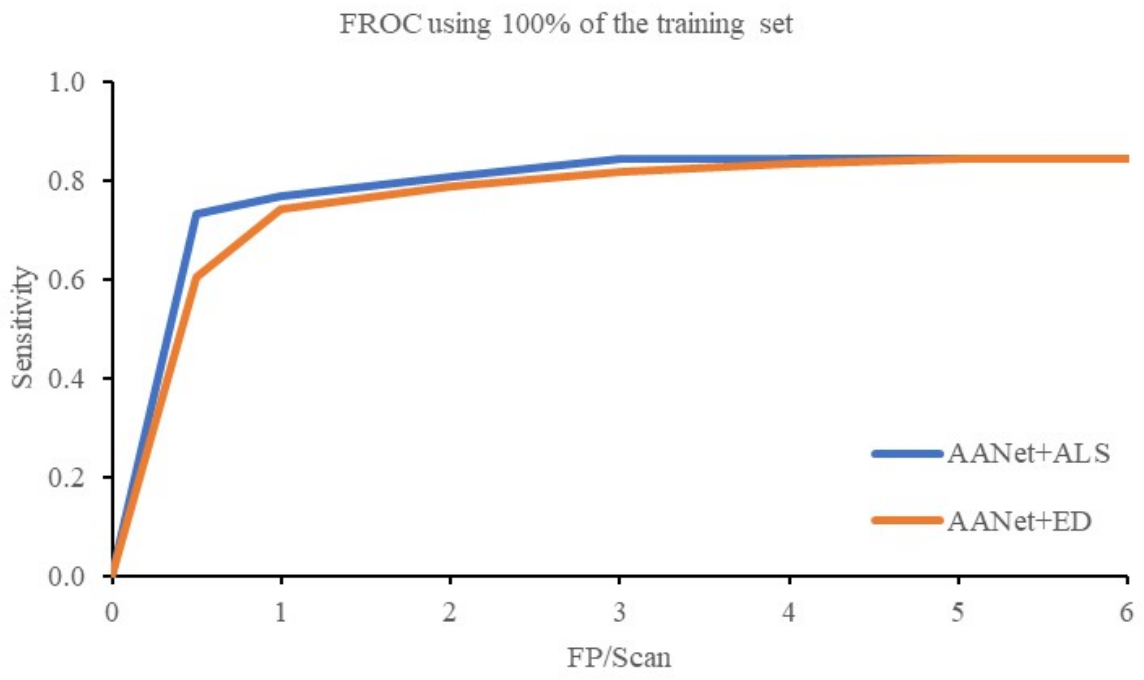

Fig. 1 FROC comparison for AANet+ALS and AANet+ED on CAD-PE, using 100% of the training set.

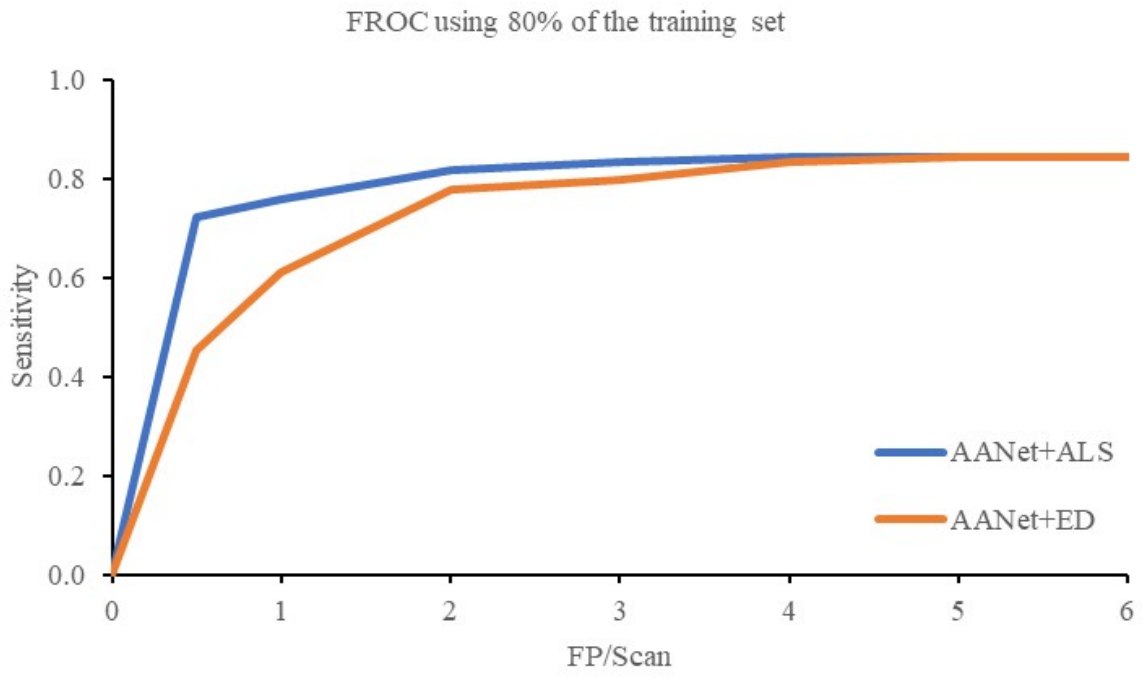

Fig. 2 FROC comparison for AANet+ALS and AANet+ED on CAD-PE, using 80% of the training set.

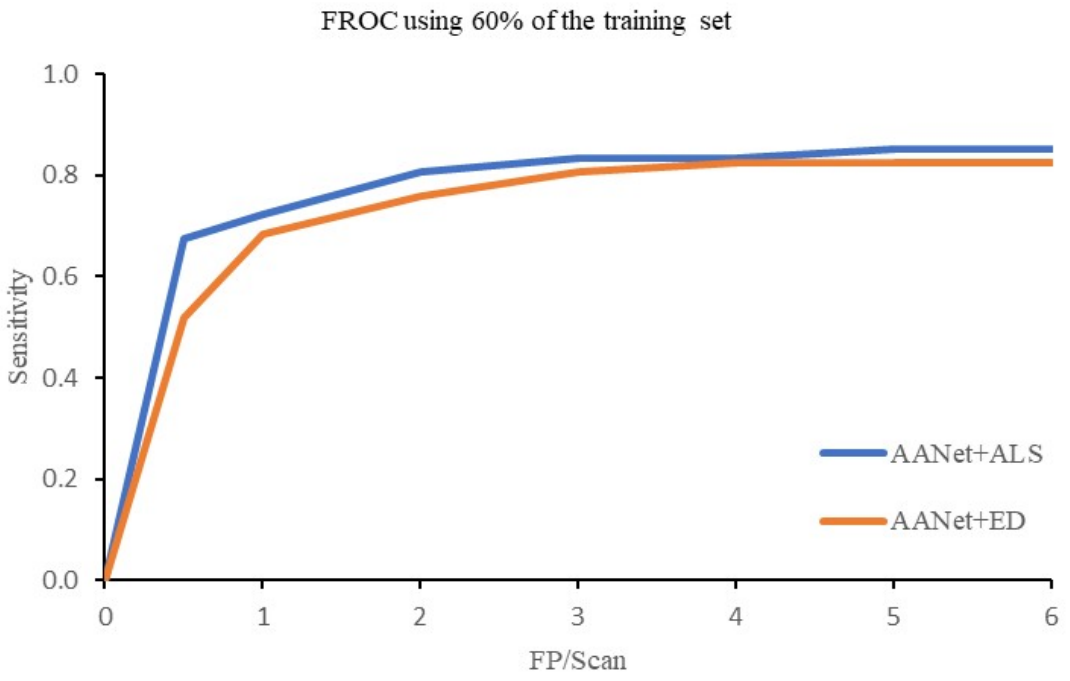

Fig. 3 FROC comparison for AANet+ALS and AANet+ED on CAD-PE using 60% of the training set.

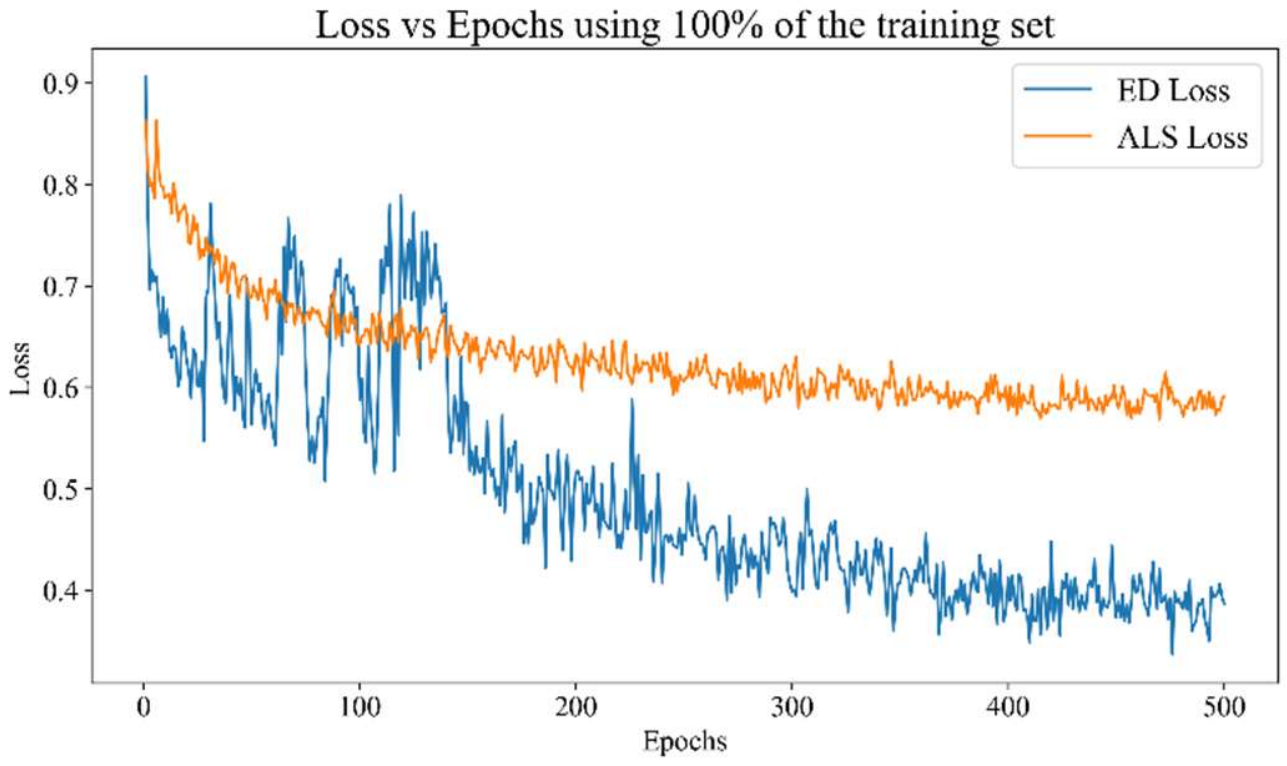

Fig. 4 Training loss values for AANet+ALS and AANet+ED, using 100% of the training set.

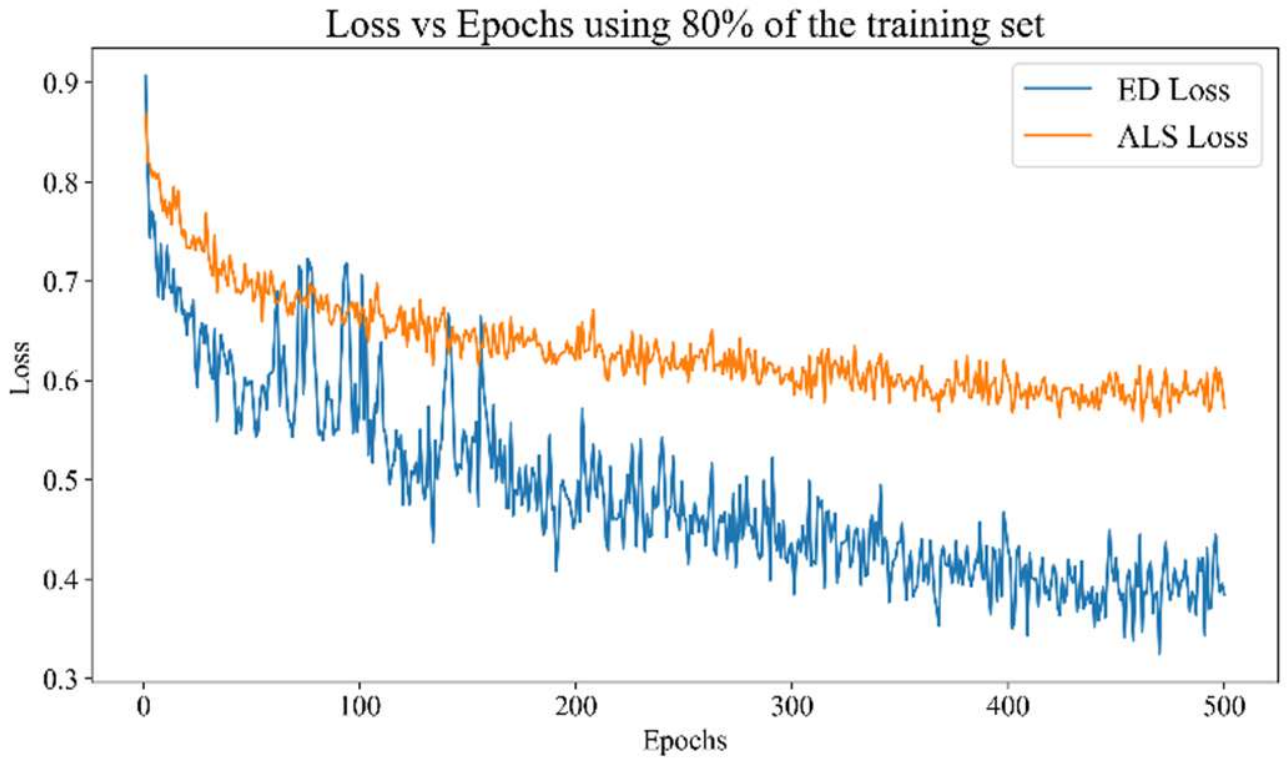

Fig. 5 Training loss values for AANet+ALS and AANet+ED, using 80% of the training set.

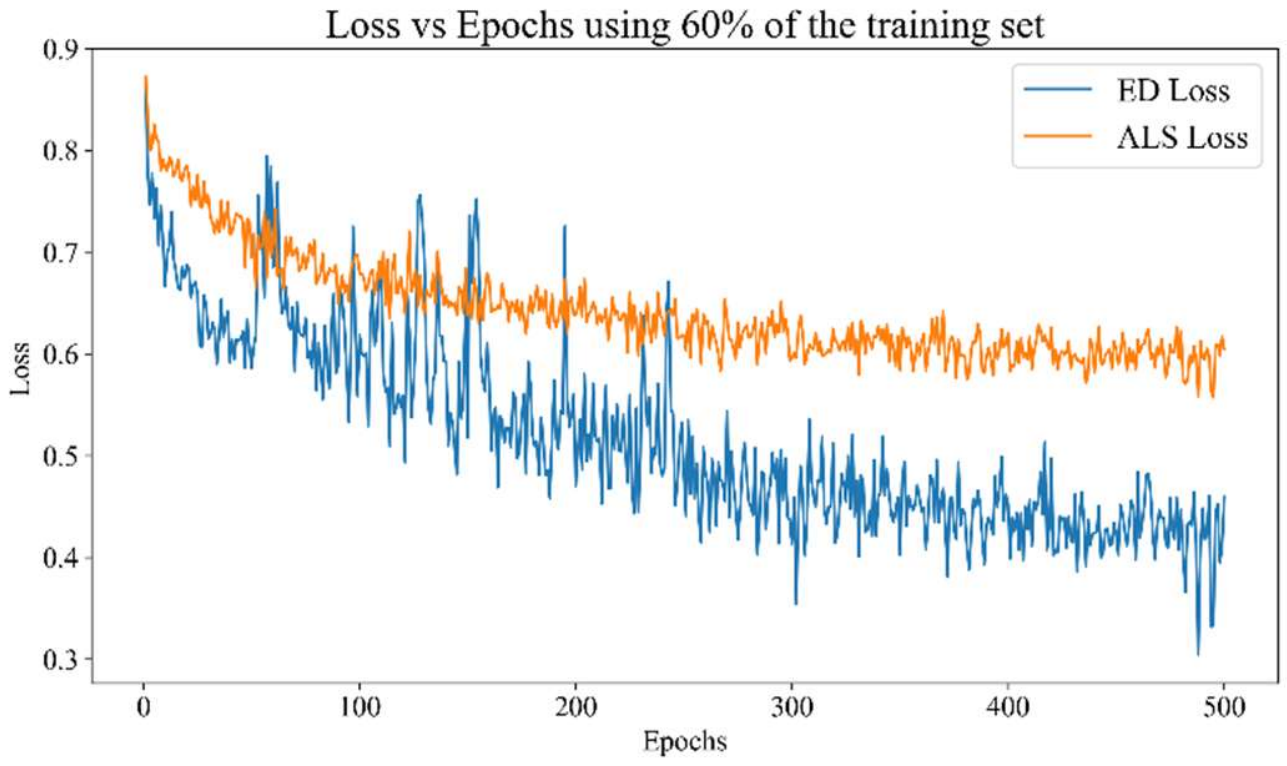

Fig. 6 Training loss values for AANet+ALS and AANet+ED, using 60% of the training set.

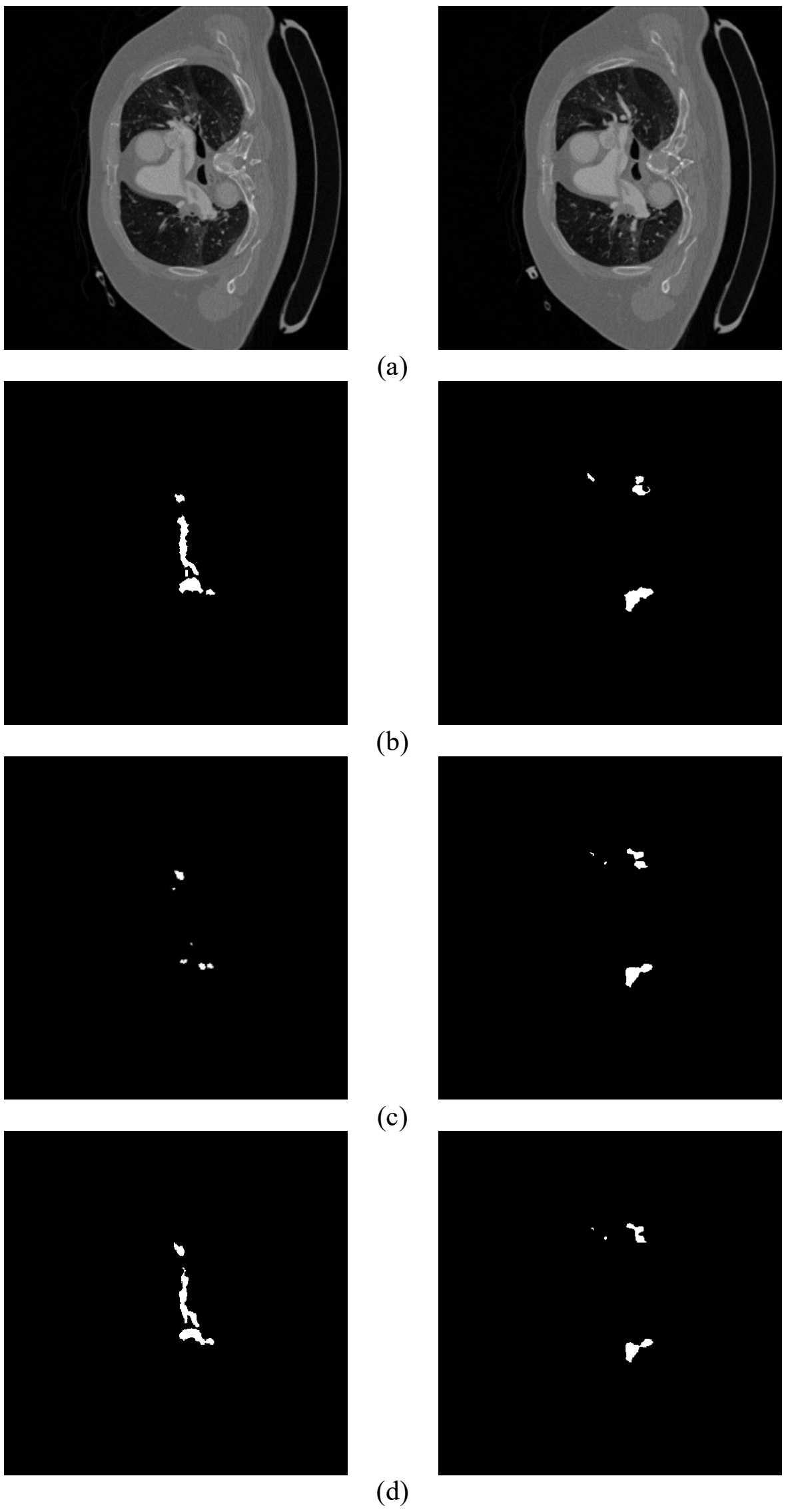

Fig. 7 Example segmentations of the proposed hybrid strategy AANet+ALS in comparison to AANet+ED. Rows depict: (a) the CTPA images, (b) the ground truth annotations, (c) the output of AANet+ED, and (d) the output of AANet+ALS.

TABLE III. FROC COMPARATIVE RESULTS USING 60% OF THE TRAINING SET

| **FP/Scan** | **Sensitivity** | |
| --- | --- | --- |
| | ***AANet+ALS*** | ***AANet+ED*** |
| 0.5 | 67.6% | 51.9% |
| 1.0 | 72.2% | 68.5% |
| 2.0 | 80.6% | 75.9% |
| 3.0 | 83.3% | 80.6% |
| 4.0 | 83.3% | 82.4% |
| 5.0 | 85.2% | 82.4% |
| 6.0 | 85.2% | 82.4% |
| ***FROC score*** | 79.6% | 74.9% |

## IV. CONCLUSIONS

In this work, we introduced a DL-based segmentation model that integrates a novel loss function variant, the ALS loss, which encompasses spatial and boundary information. The experimental comparisons of this model with the state-of-the-art model AANet+ED on a publicly available benchmark dataset demonstrated that the proposed segmentation method has:

- Higher sensitivity at low FP rates (0.5–3.0 FP/scan).
- Consistently higher FROC scores across all training subsets (60%, 80%, and 100%), indicating increased robustness and overall generalization capability.
- Clinical suitability for CTPA image segmentation with resilience to class imbalance and data scarcity. The proposed method represents a strong candidate for PE analysis in limited-annotation settings, as is the case with small clinical centers.

Future work includes: i) integration with more complex architectures such as ViTs, ii) evaluation in multiple PE datasets, and iii) encompassing information with respect to the complex and fuzzy PE geometries into the loss function.